\documentclass[conference]{IEEEtran}
\IEEEoverridecommandlockouts
\usepackage{amsmath,amssymb,amsfonts}
\usepackage{graphicx}
\usepackage{textcomp}
\usepackage{xcolor}
\usepackage{pifont}
\newcommand{\cmark}{\ding{51}}  
\newcommand{\xmark}{\ding{55}}  

\usepackage[numbers,sort&compress]{natbib}
\def\BibTeX{{\rm B\kern-.05em{\sc i\kern-.025em b}\kern-.08em
    T\kern-.1667em\lower.7ex\hbox{E}\kern-.125emX}}
\begin{document}

\title{DriveDiffuse: Iterative Multi-Camera Diffusion Feedback for Structured Driving Scene Reconstruction
}

\author{
\IEEEauthorblockN{
Jia Zhou$^{1,3}$,\;
Yifei Wang$^{2}$,\;
Hong Cai$^{3}$,\;
Wei Tian$^{1}$,\;
Anchun Zhang$^{3}$,\;
Bingzhao Gao$^{1}$
}
\IEEEauthorblockA{
$^{1}$\textit{College of Automotive and Energy Engineering, Tongji University, Shanghai, China}\\
$^{2}$\textit{Shanghai Research Institute for Intelligent Autonomous Systems, Tongji University, Shanghai, China}\\
$^{3}$\textit{Wanwu Jingxiang (Beijing) Computer System Co., Ltd., Beijing, China}\\
jia\_zhou@tongji.edu.cn;\;
yifeiwang\_gs@tongji.edu.cn;\;
caihong@51sim.com;\\
tian\_wei@tongji.edu.cn;\;
zhanganchun@51sim.com;\;
gaobz@tongji.edu.cn
}
}

\maketitle

\begin{abstract}
High-quality novel-view reconstruction is essential for autonomous driving scene simulation. Yet existing methods often degrade under free-form or off-trajectory rendering, producing blurred textures, broken lane markings, floating artifacts, and inconsistent dynamic objects. To address these issues, we propose DriveDiffuse, an iterative multi-camera diffusion feedback framework for structured driving scene reconstruction. We first represent the scene with static background, dynamic objects, and structured road components. We then render degraded novel-view images from target camera poses and restore them using a diffusion model. Different from methods that use restored images only as 2D post-processing results, DriveDiffuse feeds them back as pseudo supervision to iteratively optimize the underlying 3D representation. To improve cross-dataset applicability, we further introduce a camera-layout-adaptive multi-view packing strategy, which maps dataset-specific camera identifiers to unified azimuth-bin embeddings, enabling the diffusion model to generalize across different camera configurations. Experiments on held-out views and free-form novel trajectories show that the proposed method improves perceptual quality, photorealism at the distribution level, and structural consistency in driving scenes compared with the  reconstruction baseline. DriveDiffuse provides an effective way to integrate generative diffusion priors with explicit and structured 3D scene representations, paving the way for high-fidelity closed-loop autonomous driving simulation.
\end{abstract}

\begin{IEEEkeywords}
autonomous driving scene reconstruction, novel view synthesis, diffusion model, 3D Gaussian Splatting, multi-camera reconstruction, structured scene representation.
\end{IEEEkeywords}

\section{Introduction}
High-quality novel-view reconstruction is essential for autonomous driving simulation. Recent 3D Gaussian Splatting based methods can reproduce recorded driving trajectories with promising quality, but they often degrade when rendering free-form or off-trajectory viewpoints due to sparse and fixed multi-camera observations. As illustrated in Fig. 1, common artifacts include blurred road textures, broken lane markings, floating artifacts, and inconsistent dynamic objects, which limit their applicability to closed-loop simulation and perception evaluation.

Diffusion models provide strong generative priors for restoring degraded renderings. However, using restored images only as two-dimensional post-processing results does not improve the underlying 3D representation. In addition, diffusion models may introduce hallucinated or inconsistent structures, which can be harmful when applied to driving scenes. Therefore, an effective reconstruction framework should not only restore novel-view images, but also feed reliable restoration results back to refine the 3D scene itself.
\begin{figure}[htbp] 
		\centering 
		\includegraphics[width=\linewidth]{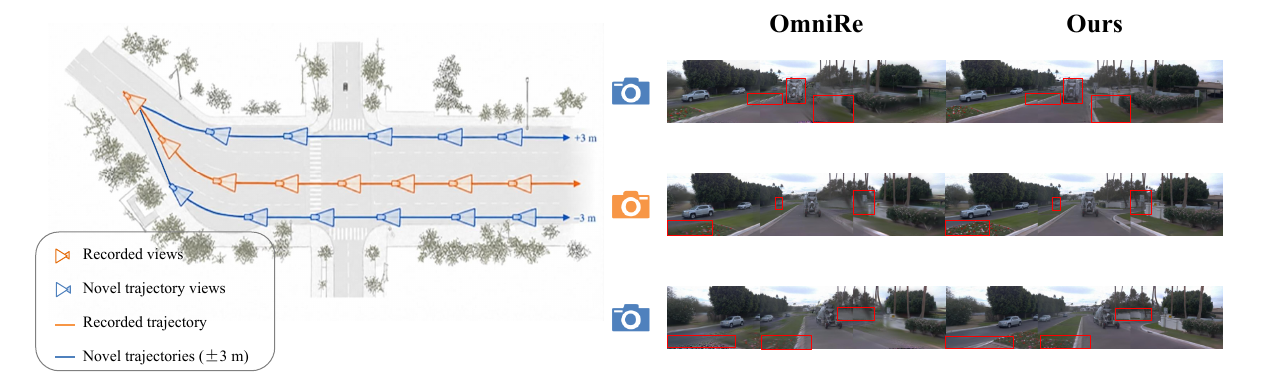} 
		\caption{Although reconstruction-based methods can render views near the recorded trajectory with reasonable quality, they often degrade on off-trajectory viewpoints. Left: recorded and shifted novel trajectories used for evaluation. Right: compared with OmniRe, our method significantly improves rendering quality on these novel-trajectory views, preserving clearer structures and finer scene details.} 
		\label{Fig.1} 
	\end{figure}

In this paper, we propose DriveDiffuse, an iterative multi-camera diffusion feedback framework for structured driving scene reconstruction. DriveDiffuse represents the scene with static background, dynamic objects, and structured road components. It renders degraded novel views from target camera poses, restores them using a multi-camera diffusion model, and feeds the restored views back as pseudo supervision to iteratively optimize the underlying 3D representation. To support different autonomous driving datasets, we further introduce a camera-layout-adaptive multi-view packing strategy based on azimuth-bin embeddings.

The main contributions of this work are summarized as follows:

1. We propose DriveDiffuse, an iterative diffusion feedback framework that uses restored novel views as pseudo supervision to refine the underlying structured 3D driving scene representation. 

2. We design a multi-camera diffusion restoration strategy that jointly restores synchronized views and improves cross-view consistency for novel-view reconstruction. 

3. We introduce a camera-layout-adaptive multi-view packing mechanism based on azimuth-bin embeddings, enabling the restoration prior to generalize across different driving datasets and camera layouts. 

4. We evaluate the proposed method on held-out views and free-form novel trajectories, demonstrating improvements in perceptual quality, photorealism at the distribution level, and driving-scene structural consistency.

\section{Related Work}

\subsection{Driving Scene Reconstruction}

Neural rendering methods have greatly advanced autonomous driving scene reconstruction. NeRF-based methods can synthesize photo-realistic views, but they are often inefficient for large-scale dynamic scenes. 3D Gaussian Splatting \cite{kerbl20233d} provides an explicit and efficient representation and has been extended to dynamic driving scenes by methods such as Street Gaussians \cite{yan2024street}, S3Gaussian \cite{huang2024textits3gaussianselfsupervisedstreetgaussians}, OmniRe \cite{chen2025omnire}, DrivingGaussian \cite{zhou2024drivinggaussian}, and AutoSplat \cite{khan2025autosplat} . These methods improve scene decomposition, dynamic-object modeling, and road-aware reconstruction. However, since they are mainly supervised by recorded trajectories, their rendering quality often degrades under off-trajectory viewpoints where road structures, lane markings, and dynamic agents are weakly observed. 

\subsection{Generative Driving View Synthesis}

Recent diffusion and video generation models have enabled controllable driving view synthesis under diverse trajectories and conditions. Methods such as FreeVS \cite{wang2025freevs}, StreetCrafter \cite{yan2025streetcrafter}, and GA-Drive \cite{zhang2026ga} generate realistic driving views along novel or user-specified trajectories using generative priors, LiDAR conditions, or geometry-guided pseudo views. Although these approaches can synthesize plausible images under large viewpoint changes, most of them do not explicitly optimize the underlying 3D scene representation, making it difficult to ensure geometry, texture, and multi-trajectory consistency for repeated rendering of the same scene.

\subsection{Scene Reconstruction with Diffusion Priors}

Diffusion priors have also been introduced to improve sparse-view or off-trajectory reconstruction. SGD \cite{yu2024sgd}, DriveDreamer4D \cite{zhao2025drivedreamer4d}, ReconDreamer \cite{ni2025recondreamer}, ReconDreamer++ \cite{zhao2025recondreamer++}, StreetCrafter \cite{yan2025streetcrafter}, FreeSim \cite{fan2025freesim}, and Difix3D+ \cite{wu2025difix3d+} use generative priors for regularization of unseen-views, online restoration, or rendering enhancement. These methods demonstrate the potential of diffusion models for reconstruction enhancement, but they mainly focus on single-view or video-level restoration. In contrast, DriveDiffuse restores synchronized multi-camera views and feeds them back as pseudo supervision to progressively refine the structured 3D Gaussian scene. In addition, it uses camera-layout-adaptive azimuth embeddings to support different driving camera configurations.

\section{method}

DriveDiffuse combines structured 3D driving-scene reconstruction with a multi-camera diffusion restoration prior. Given a reconstructed driving scene, we render degraded novel views from off-trajectory camera poses. These degraded views are restored by a three-view diffusion model and are then inserted back into the reconstruction training buffer as pseudo supervision. In this way, the diffusion prior is not only used for image post-processing, but is progressively distilled into the underlying 3D representation.

\begin{figure*}[htbp] 
		\centering 
		\includegraphics[width=\linewidth]{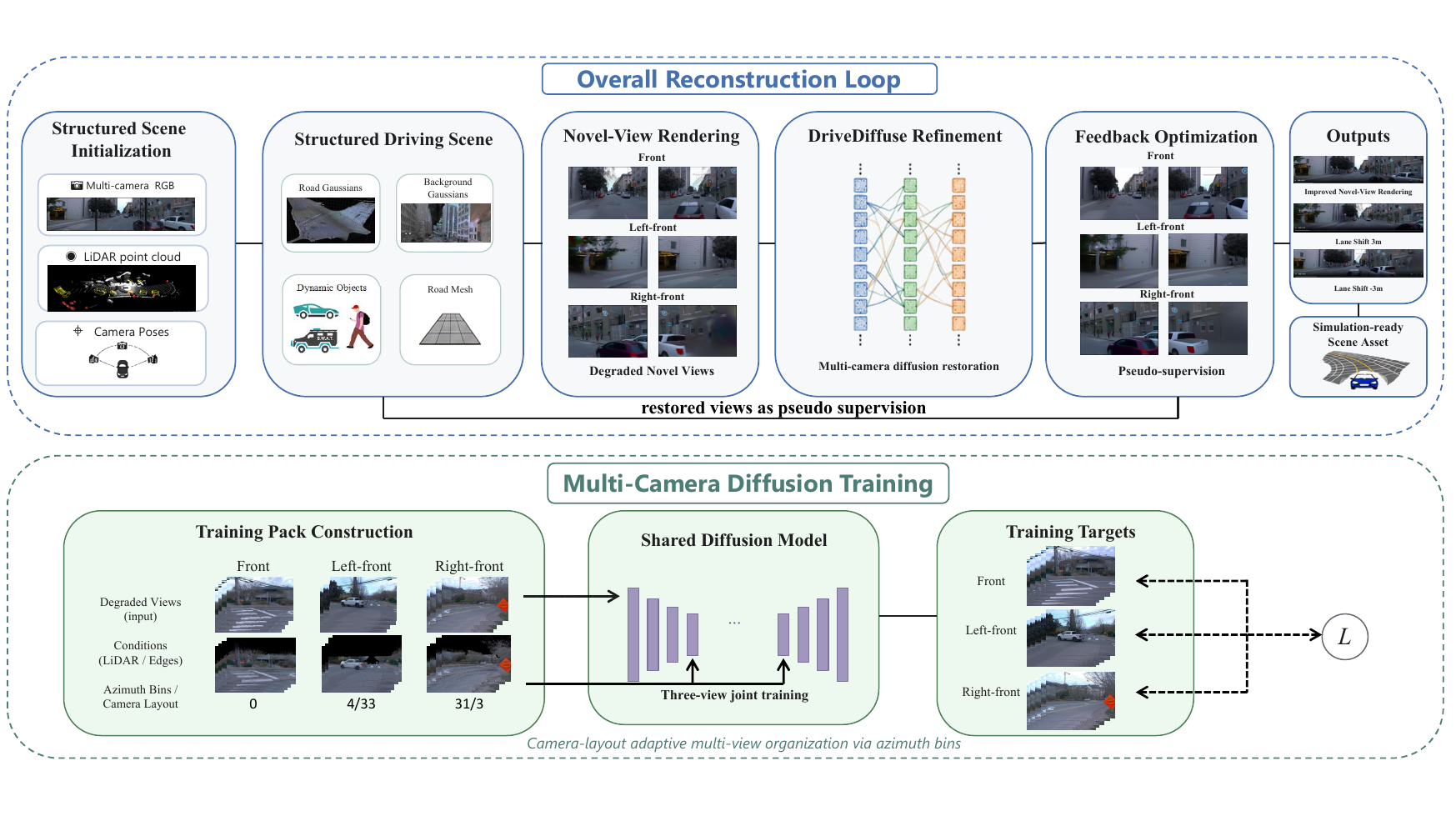} 
		\caption{Schematic illustration of DriveDiffuse. Top: the iterative reconstruction feedback loop, where degraded off-trajectory multi-camera renderings are restored by a frozen diffusion prior and then fed back as pseudo supervision to refine the structured 3D Gaussian scene.Bottom: illustrates the training of the multi-camera diffusion prior, which jointly restores synchronized views using degraded renderings, optional structural conditions, and camera-orientation embeddings. Unlike image-level post-processing, DriveDiffuse progressively transfers the diffusion restoration prior into the underlying 3D representation.} 
		\label{Fig.2}
	\end{figure*}

\subsection{Structured Driving Scene Reconstruction}

We build DriveDiffuse on top of a structured 3D Gaussian driving-scene reconstruction backbone. Given a multi-camera driving sequence $\mathcal{D}_{\mathrm{rec}} = \{I_{t,c}, K_c, P_{t,c}\}$, where $I_{t,c}$ is the image captured by camera $c$ at timestamp $t$, $K_c$ denotes the camera intrinsics, and $P_{t,c}$ denotes the camera pose, the reconstruction backbone optimizes an explicit 3D scene representation from recorded camera observations.

The scene representation is defined as
\begin{equation}
\mathcal{S} = \{\mathcal{G}_{\mathrm{bg}},\, \mathcal{G}_{\mathrm{dyn}},\, \mathcal{G}_{\mathrm{road}},\, \mathcal{M}_{\mathrm{road}}\},
\end{equation}
where $\mathcal{G}_{\mathrm{bg}}$ denotes static background Gaussians, $\mathcal{G}_{\mathrm{dyn}}$ denotes object-centric dynamic Gaussians, $\mathcal{G}_{\mathrm{road}}$ denotes road-related Gaussians, and $\mathcal{M}_{\mathrm{road}}$ denotes an optional road mesh or road prior inherited from the reconstruction backbone. These components model background regions, moving actors, and structured driving surfaces, respectively, providing a structured representation for subsequent diffusion feedback.

The reconstruction model is first optimized using recorded-view supervision:
\begin{equation}
\mathcal{L}_{\mathrm{rec}} = \sum_{(t,c)\in\Omega_{\mathrm{rec}}}
\left\| \mathcal{R}(\mathcal{S}, P_{t,c}, K_c) - I_{t,c} \right\|_1,
\end{equation}
where $\mathcal{R}(\cdot)$ denotes differentiable Gaussian rendering and the recorded views provide pixel-aligned supervision. Although this optimization produces high-quality renderings along the recorded trajectory, autonomous driving data usually contains limited ego-vehicle trajectories and fixed camera viewpoints. Therefore, when the optimized scene is rendered from off-trajectory poses, the results may contain blurred textures, broken lane markings, floating artifacts, and inconsistent dynamic objects.

Given a target novel camera pose $P^{\mathrm{novel}}_{t,c}$, the degraded novel-view rendering is
\begin{equation}
I^{\mathrm{deg}}_{t,c} = \mathcal{R}(\mathcal{S},\, P^{\mathrm{novel}}_{t,c},\, K_c).
\end{equation}
DriveDiffuse aims to restore these degraded novel views and use the restored results to further optimize the underlying scene representation.

\subsection{Diffusion Feedback Objective}

A direct way to improve novel-view rendering quality is to apply a diffusion model as a final image enhancement module. However, this strategy only improves the rendered image and does not update the 3D scene itself. DriveDiffuse instead treats diffusion-restored novel views as pseudo supervision for 3D reconstruction.

For each degraded novel rendering $I^{\mathrm{deg}}_{t,c}$, the diffusion restoration model predicts a restored pseudo target:
\begin{equation}
\hat{I}^{\mathrm{rest}}_{t,c} = \mathcal{D}_{\theta}\!\left(I^{\mathrm{deg}}_{t,c},\, C_{t,c},\, a_c\right),
\end{equation}
where $\mathcal{D}_{\theta}$ is the trained diffusion restoration prior, $C_{t,c}$ denotes optional structural conditions such as LiDAR projection, and $a_c$ denotes the camera-orientation embedding.

The restored image is then used to supervise the current 3D scene under the corresponding novel camera pose:
\begin{equation}
\mathcal{L}_{\mathrm{fb}} = \sum_{(t,c)\in\Omega_{\mathrm{novel}}}
M_{t,c}
\left\| \mathcal{R}(\mathcal{S}, P^{\mathrm{novel}}_{t,c}, K_c) - \hat{I}^{\mathrm{rest}}_{t,c} \right\|_1,
\end{equation}
where $M_{t,c}$ is an optional reliability mask. In the simplest setting, $M_{t,c}$ is set to an all-one mask. When valid masks, LiDAR visibility, or confidence estimates are available, unreliable pseudo-supervision regions can be suppressed.

The total reconstruction objective is
\begin{equation}
\mathcal{L}_{\mathrm{total}} = \mathcal{L}_{\mathrm{rec}}
+ \lambda_{\mathrm{fb}}\,\mathcal{L}_{\mathrm{fb}}
+ \lambda_{\mathrm{reg}}\,\mathcal{L}_{\mathrm{reg}},
\end{equation}
where $\mathcal{L}_{\mathrm{reg}}$ contains regularization terms from the reconstruction backbone. This feedback formulation allows the diffusion prior to improve the underlying 3D representation instead of only enhancing the final rendered images.

\subsection{Camera-Layout-Adaptive Multi-Camera Diffusion Prior}

To improve per-view fidelity and cross-camera consistency, DriveDiffuse trains a camera-layout-adaptive multi-camera diffusion restoration prior. Instead of restoring each camera independently, synchronized views at the same timestamp are grouped into a multi-camera frame pack:
\begin{equation}
\mathcal{P}_{t} = \left\{
\left(I^{\mathrm{src}}_{t,c_i},\; I^{\mathrm{gt}}_{t,c_i},\; C_{t,c_i},\; a_{c_i}\right)
\right\}_{i=1}^{N},
\end{equation}
where $I^{\mathrm{src}}_{t,c_i}$ is the degraded rendering of camera $c_i$, $I^{\mathrm{gt}}_{t,c_i}$ is the corresponding clean target image, $C_{t,c_i}$ denotes optional structural conditions such as LiDAR projection, and $a_{c_i}$ is the azimuth-bin embedding that encodes the camera direction. In our main setting, $N=3$, corresponding to front, left-front, and right-front views.

Different autonomous driving datasets have different camera numbers, camera identifiers, mounting angles, and fields of view. Directly binding the diffusion model to dataset-specific camera names may reduce its cross-dataset applicability. To address this issue, DriveDiffuse maps selected cameras into unified azimuth-bin embeddings according to their approximate directions in the ego-vehicle coordinate system:
\begin{equation}
a_c = \mathrm{Bin}(\phi_c),
\end{equation}
where $\phi_c$ is the azimuth angle of camera $c$. The azimuth-bin mapping can be specified by dataset configuration or computed from camera extrinsics when available. This design allows different camera layouts, such as three-camera and seven-camera settings, to share the same diffusion restoration interface without changing the model architecture.

The restoration prior is based on a FLUX-style rectified-flow Transformer. For each view, the clean target image is encoded into latent tokens and perturbed at a sampled flow time $\tau$. The degraded rendering and optional structural condition are also encoded as condition tokens. Tokens from all synchronized views are concatenated into a unified multi-view sequence:
\begin{equation}
Z_t = \left[
Z^{\tau}_{t,c_{1:N}},\;
Z^{\mathrm{src}}_{t,c_{1:N}},\;
Z^{\mathrm{cond}}_{t,c_{1:N}}
\right],
\end{equation}
where $Z^{\tau}$ denotes noisy target tokens, $Z^{\mathrm{src}}$ denotes degraded source tokens, and $Z^{\mathrm{cond}}$ denotes optional condition tokens. When structural guidance is not used, the condition tokens are omitted. View-aware image IDs and azimuth-bin embeddings are used to distinguish different token types and camera orientations.

The shared Transformer denoiser predicts the rectified-flow direction for all target views jointly:
\begin{equation}
\hat{v}_{t} = F_{\theta}(Z_t,\, A_t,\, \tau),
\end{equation}
where $A_t = \{a_{c_i}\}_{i=1}^{N}$ contains the azimuth-bin embeddings of all selected views. The predicted target tokens are then split according to camera views and decoded into restored images.

The diffusion training objective is defined as the sum of per-view restoration losses:
\begin{equation}
\begin{aligned}
\mathcal{L}_{\mathrm{diff}} = \sum_{i=1}^{N}
\Big(
&\lambda_{\mathrm{fm}}\mathcal{L}^{i}_{\mathrm{fm}}
+ \lambda_{\mathrm{lat}}\mathcal{L}^{i}_{\mathrm{lat}} \\
+\; &\lambda_{\mathrm{img}}\mathcal{L}^{i}_{\mathrm{img}}
+ \lambda_{\mathrm{edge}}\mathcal{L}^{i}_{\mathrm{edge}}
+ \lambda_{\mathrm{src}}\mathcal{L}^{i}_{\mathrm{src}}
\Big).
\end{aligned}
\end{equation}
Here, $\mathcal{L}_{\mathrm{fm}}$ supervises the rectified-flow prediction, $\mathcal{L}_{\mathrm{lat}}$ aligns the estimated clean latent with the target latent, $\mathcal{L}_{\mathrm{img}}$ constrains the decoded RGB image, $\mathcal{L}_{\mathrm{edge}}$ preserves local structures such as lane markings and object boundaries, and $\mathcal{L}_{\mathrm{src}}$ discourages unnecessary hallucination by preserving reliable information from the degraded source rendering.

Since all synchronized views are processed in a shared Transformer sequence, cross-camera information can be exchanged through self-attention. This design encourages consistent road appearance, object texture, and illumination across cameras, reducing view-wise hallucination compared with independent single-view restoration.

\subsection{Iterative Diffusion Feedback Optimization}

After the multi-camera diffusion prior is trained, it is frozen and integrated into the reconstruction process as an iterative feedback module. At selected training iterations, the current scene representation $\mathcal{S}_k$ renders a set of degraded novel views:
\begin{equation}
I^{\mathrm{deg}}_{k,t,c} = \mathcal{R}\!\left(\mathcal{S}_k,\, P^{\mathrm{novel}}_{t,c},\, K_c\right).
\end{equation}
These degraded renderings are grouped into synchronized multi-camera packs using the camera-layout-adaptive strategy described above. Each pack is then restored by the trained diffusion prior:
\begin{equation}
\left\{\hat{I}^{\mathrm{rest}}_{k,t,c_i}\right\}_{i=1}^{N}
= \mathcal{D}_{\theta}\!\left(\left\{I^{\mathrm{deg}}_{k,t,c_i},\, C_{t,c_i},\, a_{c_i}\right\}_{i=1}^{N}\right).
\end{equation}
The restored images are mapped back to their original camera metadata and novel-view indices through a diffusion manifest, and then inserted into the novel-view training buffer as pseudo supervision. In implementation, the feedback supervision is applied through the original reconstruction loss interface, so no separate rendering pipeline is required.

This feedback process is repeated during training. At each feedback iteration, the current 3D scene renders novel views, the diffusion prior restores them, and the restored views are used to supervise subsequent optimization. As the scene representation improves, its novel-view renderings become less degraded, which further improves the quality of later diffusion restoration. This closed loop between reconstruction and generation makes the optimized scene more robust under off-trajectory camera poses, producing clearer road textures, more complete lane markings, fewer floating artifacts, and more consistent multi-camera renderings.

\section{Experiments}

\subsection{Experimental Setup}

We evaluate DriveDiffuse on Waymo and Argoverse under recorded-view and off-trajectory novel-view settings. Recorded or held-out views are evaluated with PSNR, SSIM, and LPIPS using pixel-aligned ground truth. Off-trajectory views are generated by shifting the camera trajectory and are evaluated with FID, since pixel-aligned RGB ground truth is unavailable. During training, degraded novel views rendered from shifted poses are grouped into synchronized three-view packs, restored by the multi-camera diffusion prior, and inserted into the reconstruction buffer as pseudo supervision.

\subsection{Quantitative Comparison with Existing Methods}
We compare DriveDiffuse with representative driving-scene reconstruction methods, including StreetGaussian and OmniRe. As shown in Table I, DriveDiffuse achieves the best PSNR and SSIM and obtains the lowest FID on the $\pm 3$m shifted novel trajectory. This indicates that the proposed diffusion feedback improves off-trajectory photorealism while maintaining strong recorded-view reconstruction quality. Although StreetGaussian obtains a lower LPIPS, its much higher FID suggests that good recorded-view perceptual similarity does not necessarily lead to robust novel-view rendering.

\begin{table}[htbp]
\centering
\caption{Quantitative comparison with existing reconstruction methods. PSNR, SSIM, and LPIPS are computed on recorded or held-out views with ground truth. FID is computed on off-trajectory novel views without RGB ground truth.}
\label{tab:quant}
\resizebox{\linewidth}{!}{
\begin{tabular}{lcccc}
\hline
\textbf{Method} & \textbf{PSNR}$\uparrow$ & \textbf{SSIM}$\uparrow$ & \textbf{LPIPS}$\downarrow$ & \textbf{FID ($\pm$3m)}$\downarrow$ \\
\hline
StreetGaussian & 25.76 & 0.87 & \textbf{0.13} & 130.75 \\
OmniRe         & 26.96 & 0.83 & 0.26 & 87.91  \\
DriveDiffuse   & \textbf{29.25} & \textbf{0.89} & 0.16 & \textbf{69.85} \\
\hline
\end{tabular}
}
\end{table}

\begin{figure}[htbp]
    \centering
    \includegraphics[width=\linewidth]{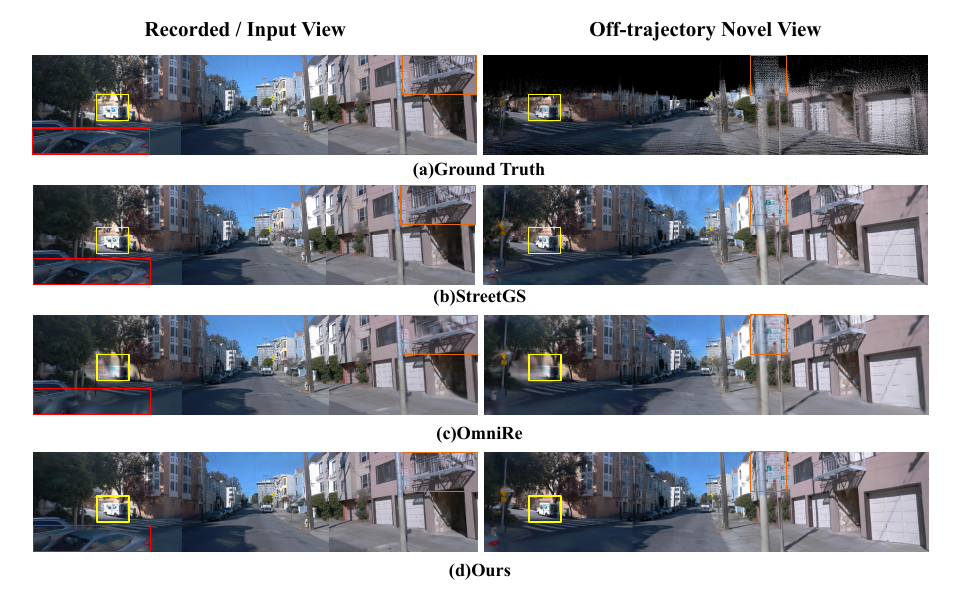}
    \caption{Qualitative comparison with the reconstruction baselines in Table I. Compared with StreetGaussian and OmniRe, DriveDiffuse better preserves local structures, object appearance, and scene details under off-trajectory novel views. Colored boxes highlight representative regions for comparison.}
    \label{fig:3}
\end{figure}

The qualitative comparison in Fig. 3 further supports these results. Under off-trajectory viewpoints, existing methods show visible degradation, such as blurred local textures, incomplete structures, and inconsistent object appearance. In contrast, DriveDiffuse preserves clearer scene details and produces more coherent novel-view renderings. Fig. 4 additionally shows DriveDiffuse under different lateral trajectory shifts, where the proposed method remains stable under $\pm 3$m and $\pm 6$m offsets.

\begin{figure*}[htbp]
    \centering
    \includegraphics[width=\linewidth]{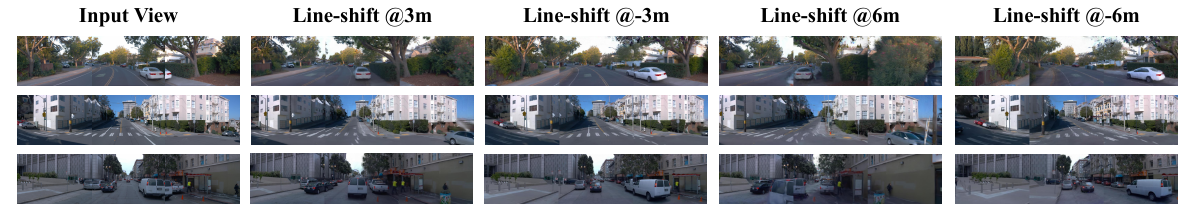}
    \caption{Qualitative results on off-trajectory novel views with different lateral trajectory shifts. The input view is rendered near the recorded trajectory, while the remaining columns show novel-view renderings under $\pm 3$m and $\pm 6$m line-shift settings. DriveDiffuse maintains visually realistic and structurally coherent results even under large viewpoint deviations, preserving road textures, lane-marking continuity, object appearance, and overall scene layout.}
    \label{fig:4}
\end{figure*}

\subsection{Ablation Study}

We further conduct ablation studies to analyze the contribution of diffusion feedback and multi-camera joint restoration. Base Reconstruction removes diffusion feedback and uses only recorded-view supervision. Single-view Feedback independently restores each novel view and feeds the restored result back into the reconstruction process. DriveDiffuse is the full model with synchronized three-view restoration, azimuth-bin camera encoding, LiDAR conditioning, and iterative feedback optimization.

Since Single-view Feedback removes both joint multi-camera restoration and LiDAR conditioning, it is used as a weaker feedback baseline rather than a strictly controlled LiDAR-only ablation. The comparison between Base Reconstruction and Single-view Feedback verifies the benefit of diffusion feedback, while the comparison between Single-view Feedback and DriveDiffuse demonstrates the practical gain of multi-camera structured feedback.

\begin{table}[htbp]
\centering
\caption{Ablation study. PSNR, SSIM, and LPIPS are computed on recorded or held-out views. FID is computed on off-trajectory novel views.}
\label{tab:ablation}
\resizebox{\linewidth}{!}{
\begin{tabular}{lcccccccc}
\hline
\textbf{Variant} & \textbf{Feedback} & \textbf{Joint 3-view} & \textbf{Azimuth-bin}
& \textbf{PSNR}$\uparrow$ & \textbf{SSIM}$\uparrow$ & \textbf{LPIPS}$\downarrow$ & \textbf{FID}$\downarrow$ \\
\hline
Base Reconstruction  & \xmark & \xmark & \xmark & 26.96 & 0.83 & 0.26 & 87.91 \\
Single-view Feedback & \cmark & \xmark & \xmark & 28.97 & 0.88 & 0.17 & 71.11 \\
DriveDiffuse         & \cmark & \cmark & \cmark & \textbf{29.25} & \textbf{0.89} & \textbf{0.16} & \textbf{69.85} \\
\hline
\end{tabular}
}
\end{table}

As shown in Table II, diffusion feedback improves the reconstructed 3D scene compared with Base Reconstruction. The full DriveDiffuse model further improves novel-view quality by restoring synchronized views jointly and using camera-layout-aware embeddings. These results indicate that the proposed multi-camera feedback mechanism is more effective than applying diffusion feedback independently to each camera view.

As shown in Fig.5, Base Reconstruction suffers from obvious off-trajectory artifacts due to insufficient supervision under novel viewpoints. Single-view Feedback improves local appearance but lacks synchronized cross-camera constraints, which may lead to view-wise inconsistency. DriveDiffuse jointly restores three synchronized views and feeds them back into the reconstruction process, producing more coherent left-front, front, and right-front renderings.

\begin{figure}[htbp]
    \centering
    \includegraphics[width=\linewidth]{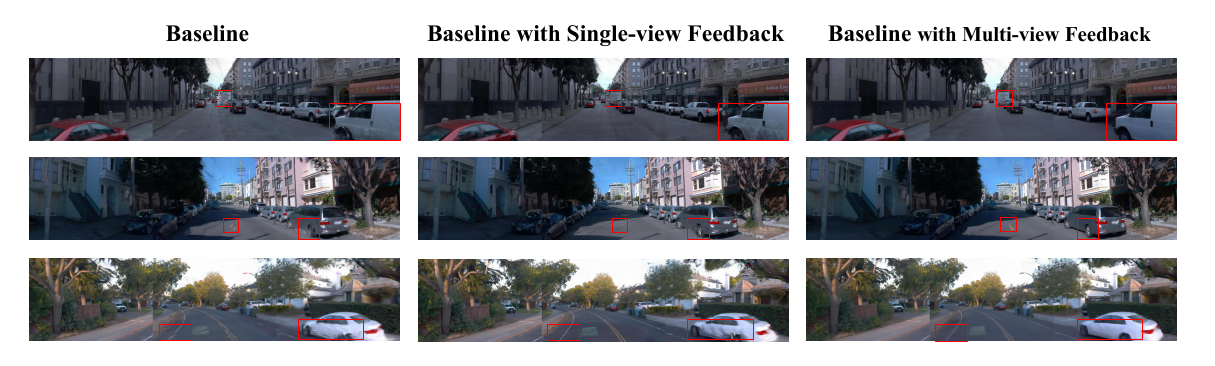}
    \caption{ Qualitative ablation comparison. Base Reconstruction suffers from off-trajectory artifacts. Single-view Feedback improves local appearance but lacks synchronized cross-camera constraints. DriveDiffuse produces more coherent multi-camera renderings under shifted viewpoints.}
    \label{fig:5}
\end{figure}

\section{CONCLUSIONS}
In this paper, we propose DriveDiffuse, an iterative multi-camera diffusion feedback framework for structured driving scene reconstruction. DriveDiffuse feeds diffusion-restored novel views back into 3D optimization as pseudo supervision, improving the underlying scene representation beyond image-level post-processing. With synchronized multi-camera restoration and camera-layout-adaptive azimuth embeddings, the proposed method improves off-trajectory rendering quality, cross-camera consistency, and novel-view FID compared with existing reconstruction baselines.

Limitations remain in the reliability of diffusion-restored pseudo labels, the lack of full-surround camera modeling, and the entanglement between LiDAR conditioning and multi-camera restoration. Future work will address these issues through more robust pseudo-label filtering and full-surround feedback.

\bibliographystyle{unsrt}
\bibliography{reference}

\end{document}